\documentclass[letterpaper]{article} %
\usepackage[preprint]{aaai2027}  %
\usepackage[hyphens]{url}  %
\usepackage{graphicx} %
\usepackage{natbib}  %
\usepackage{caption} %
\usepackage{booktabs}

\usepackage{amsmath}
\usepackage{amsfonts}
\usepackage{amsthm}
\usepackage{mathtools}
\usepackage{siunitx}
\usepackage{thmtools,thm-restate}
\usepackage{microtype}
\usepackage[inline]{enumitem} %
\usepackage{subcaption}
\usepackage{threeparttable}
\usepackage{cancel}
\usepackage[capitalize]{cleveref}

\AtBeginEnvironment{tabular}{\small}

\declaretheorem{theorem}

\declaretheorem[style=plain,sharenumber=theorem]{corollary}
\declaretheorem[style=plain,sharenumber=theorem]{proposition}

\declaretheorem[style=definition,sharenumber=theorem]{definition}
\declaretheorem[style=definition,sharenumber=theorem]{example}
\declaretheorem[style=definition]{case}

\newcolumntype{R}{>{\displaystyle}r}
\newcolumntype{C}{>{\displaystyle}c}
\newcolumntype{L}{>{\displaystyle}l}
\newcolumntype{D}{>{$(}l<{)$}}

\let\oldexists\exists
\let\exists\relax
\DeclareMathOperator{\exists}{\oldexists}

\providecommand\given{} %
\newcommand\SetSymbol[1][]{
   \nonscript\,#1\vert \allowbreak \nonscript\,\mathopen{}}
\DeclarePairedDelimiterX\Set[1]{\lbrace}{\rbrace}%
 { \renewcommand\given{\SetSymbol[\delimsize]} #1 }
\DeclarePairedDelimiterX{\Bkt}[1]{[}{]}{#1}
\DeclarePairedDelimiterX{\Paren}[1]{(}{)}{#1}
\DeclarePairedDelimiterX{\Abs}[1]{\lvert}{\rvert}{#1}
\DeclarePairedDelimiterX{\Ang}[1]{\langle}{\rangle}{#1}
\DeclarePairedDelimiterX{\Ceil}[1]{\lceil}{\rceil}{#1}
\DeclarePairedDelimiterX{\Floor}[1]{\lfloor}{\rfloor}{#1}

\newcommand{\BB}{\mathbb{B}}
\newcommand{\FF}{\mathcal{F}}

\newcommand{\MM}{\mathcal{M}}

\newcommand{\QQ}{\mathcal{Q}}
\newcommand{\RR}{\mathbb{R}}
\newcommand{\ve}{\vec{e}}
\newcommand{\vr}{\vec{r}}
\newcommand{\vv}{\vec{v}}

\DeclareMathOperator{\WW}{W}
\newcommand{\W}[2][]{
    \ifstrempty{#1}{%
        \WW\Bkt*{#2}%
    }{%
        \WW_{#1}\Bkt*{#2}%
    }%
}
\newcommand{\ctxW}[2]{
        \WW_{2}^{#1}\Bkt*{#2}%
}

\newcommand{\PR}[1]{\Pr\Bkt*{\renewcommand\given{\SetSymbol[\delimsize]} #1}}
\DeclareMathOperator{\Rop}{\rotatebox[origin=c]{180}{\textup{\textsf{R}}}}
\newcommand{\R}[1]{\ensuremath{\Rop^{#1}}}
\DeclareMathOperator{\A}{\mathcal{A}}
\newcommand{\Ass}[1]{\A\Paren{#1}}

\newlist{parenenum}{enumerate*}{1}
\setlist[parenenum]{label=(\arabic*)}

\DeclareSIUnit{\second}{sec}

\newcommand{\tool}[1]{\texttt{#1}}

\DeclareMathOperator{\var}{var}
\DeclareMathOperator{\vars}{vars}

\DeclareMathOperator{\ite}{ite}
\DeclareMathOperator{\maj}{maj}
\DeclareMathOperator{\ctx}{\mathsf{ctx}}
\DeclareMathOperator{\sgn}{sgn}

\newcommand{\class}[1]{\textsf{#1}}

\newcommand{\npt}{\class{NP}}
\newcommand{\conpt}{\class{coNP}}

\newcommand{\sharppt}{\class{\#P}}

\title{Stochastic Boolean Satisfiability with Signed Weights (Extended Version)}
\author {
    Che Cheng\textsuperscript{\rm 1},
    Jung Cheng Lin\textsuperscript{\rm 1},
    Jie-Hong Roland Jiang\textsuperscript{\rm 1,\rm 2}\corresponding
}
\affiliations {
    \textsuperscript{\rm 1}Graduate Institute of Electronics Engineering, National Taiwan University, Taipei, Taiwan\\
    \textsuperscript{\rm 2}Department of Electrical Engineering, National Taiwan University, Taipei, Taiwan\\
    \{f11943097, r13943149, jhjiang\}@ntu.edu.tw
}

\begin{document}
\maketitle              %
\begin{abstract}
    We introduce a generalization of stochastic Boolean satisfiability (SSAT) that allows randomized quantifiers to carry negative values,
    enabling reasoning under non-standard,
    conflicting,
    and antagonistic probabilistic assumptions.
    This extension allows SSAT to natively model systems with adversarial behavior,
    contradictory evidence,
    or unconventional uncertainty measures.
    We formally define the semantics of SSAT with signed weights,
    analyze its theoretical properties,
    and develop sound solving techniques that handle signed weights while preserving correctness.
    Empirical results demonstrate the applicability and effectiveness of our approach in new problem domains that are hard to express under traditional SSAT frameworks.
\end{abstract}

\begin{links}
    \link{Datasets}{https://github.com/NTU-ALComLab/SSAT-with-Signed-Weights-Benchmarks}
\end{links}

\section{Introduction}\label{sec:intro}
The practical success of Boolean satisfiability solving (SAT) has led to a wide range of applications in numerous fields.
Despite the success,
the $\npt$-complete complexity of SAT limits its use in more challenging applications.
Various formalisms beyond SAT have been studied to meet different needs.
One major direction is counting-related tasks, such as weighted/unweighted model counting (WMC/MC)~\cite{MC},
maximum model counting~\cite{maximum_MC},
and stochastic Boolean satisfiability (SSAT)~\cite{game_against_nature,SSAT}.
Model counting is the task of counting the number of satisfying assignments of a given propositional formula.
Its weighted variant gives a weight to each variable and its negation,
and asks for the total weight of satisfying assignments.
SSAT further combines the counting nature of WMC and the quantified decision making of quantified Boolean formulas (QBF)~\cite{handbook_SAT},
which makes it suitable for modeling tasks involving decision making under uncertainty.

Although non-negative or probability-valued weights are implicitly assumed in most previous work on SSAT,
there are applications that cannot be intuitively encoded under such assumptions.
In particular,
satisfying the formula is always beneficial for the existential variables regardless of the prefix structure,
which fails to capture the scenario where completely opposite goals may be beneficial under different circumstances.
SSAT with signed weights enables encoding for such problems and may benefit potential applications in security and privacy analysis.

When WMC is of concern,
the generalization with signed weights is natural and fruitful.
Despite the potential numerical complication~\cite{MC_numerical},
the algorithms for positive weights generalize straightforwardly~\cite{WMC_neg}.
It has also been reported that allowing signed weights enables a more solver-friendly CNF encoding in WMC~\cite{WMC_Tseitin}.
Many modern weighted model counters also support negative weights natively~\cite{Simulate_QC_MC,MCC2024Instances,MC_competition}.

In this paper,
we investigate the properties of SSAT formulas with signed weights.
Contrary to the case in WMC,
generalizing SSAT formulas with signed weights turns out to be rather nontrivial.
Our contributions include the following:
\begin{itemize}
    \item We provide the formal definitions for the syntax and semantics of SSAT with signed weights.
          In particular,
          we show that two originally equivalent definitions of SSAT semantics become different when signed weights are introduced.
          We focus on the strategy-based semantics.
    \item We study the properties of SSAT with signed weights and propose a procedure that transforms an SSAT formula with signed weights into a standard SSAT formula.
    \item We demonstrate two potential applications of the new formalism,
          namely the security analysis of randomly mapped cache~\cite{CaSA} and differential privacy~\cite{DP_complexity_loopless},
          where previously known methods are either incomplete or lack theoretical guarantees.
          Preliminary experiments show the applicability of the newly proposed formalism and the challenges it poses to SSAT solving:
          the tested SSAT solvers perform worse when signed weights are introduced.
\end{itemize}

Recently,
the maximum model counter \tool{d4Max}~\cite{d4Max} has been extended to accommodate negative and complex weights in order to tackle the exact synthesis problem for quantum circuits~\cite{QuokkaSharp}.
However,
while their implementation supports negative weights for literals,
it is implicitly assumed that every assignment to the maximizing variables corresponds to a non-negative weight,
which is the case for the quantum synthesis task~\cite{quokka_private}.
This allows their implementation to exploit techniques that are otherwise unsound in general.
When the assumption is not met,
their solver produces erroneous results.
We compare with this tool when the assumption is met in the experiments.

\section{Preliminaries}\label{sec:prelim}
We define here the notations used throughout the paper,
and briefly review the syntax and semantics of both weighted model counting (WMC) and SSAT.

Boolean values \textsc{true} and \textsc{false} are denoted by $\top$ and $\bot$,
respectively.
Boolean connectives $\neg$,
$\wedge$,
$\vee$,
$\oplus$,
and $\leftrightarrow$ are interpreted with their conventional semantics.
We also use the \emph{if-then-else} operator,
defined as $\ite(x,y,z)\coloneqq (x\wedge y)\vee (\neg x\wedge z)$;
and the \emph{majority} operator,
defined as $\maj(x,y,z)\coloneqq (x\wedge y)\vee (x\wedge z)\vee(y\wedge z)$.

A \emph{literal} $l$ is a Boolean variable $v$ or its negation $\neg v$,
and we write $\var(l)=v$ to denote the corresponding Boolean variable.
A clause $C$ is a disjunction of literals.
A Boolean formula $\phi$ is in conjunctive normal form (CNF) if it is a conjunction of clauses.
We also view a clause $C$ as a set of literals and a CNF formula $\phi$ as a set of clauses whenever appropriate.
The \emph{substitution} of variable $v$ with formula $\psi$ in formula $\phi$ is denoted by $\phi[\psi/v]$.

Let $\vv$ be a set of Boolean variables.
An \emph{assignment} $\alpha$ on $\vv$ is a mapping from $\vv$ to $\BB=\Set{\top,\bot}$,
and we denote the set of all possible assignments on $\vv$ by $\Ass{\vv}$.
The \emph{concatenation} of assignments $\alpha\in\Ass{\vv}$ and $\alpha'\in \Ass{\vv'}$,
where $\vv\cap \vv'=\emptyset$,
is the assignment $\alpha\sqcup\alpha'\in\Ass{\vv\cup \vv'}$ that maps each $v\in \vv$ to $\alpha(v)$ and each $v'\in \vv'$ to $\alpha'(v')$.
The \emph{projection} of formula $\phi$ over variables $\vv$ onto an assignment $\alpha$ on $\vv'\subseteq \vv$ is denoted by $\phi[\alpha]$,
which is obtained by substituting each occurrence of each $v\in \vv'$ with the Boolean value $\alpha(v)$.
We also view an assignment $\alpha$ on $\vv$ as the set of literals of $\vv$ according to the polarity of $\alpha$,
i.e.,
$\Set{v\given \alpha(v)=\top}\cup \Set{\neg v\given \alpha(v)=\bot}$.

We denote the set of variables occurring in a formula $\phi$ by $\vars(\phi)$,
and abuse the notation to also specify the domain of an assignment,
i.e.,
for an assignment $\alpha$ on $\vv$,
$\vars(\alpha)=\vv$.
Note that $\vars(\phi[\psi/v])=\Paren{\vars(\phi)\setminus\Set{v}}\cup \vars(\psi)$,
and that $\vars(\phi[\alpha])=\vars(\phi)\setminus\vars(\alpha)$.

\subsection{Weighted Model Counting}
Weighted model counting (WMC) is concerned with the weighted summation of all satisfying assignments of a Boolean formula.
Formally,
given a Boolean formula $\phi$ over $\vv$ and a \emph{weight function} $w$ that maps any literal $l$ with $\var(l)\in \vv$ to $w(l)\in \RR$,
the weighted model counting problem aims to compute
\(
\W{\phi}\coloneqq\sum_{\alpha\in \Ass{\vv}:\phi[\alpha]\equiv\top}\prod_{l\in\alpha}w(l)
\).

An important property of weighted model counting is the \emph{determinism} property of the formula.
\begin{proposition}[Model Counting with Determinism~\cite{MC}]\label{prop:WMC_determinism}
    If $\phi_1$ and $\phi_2$ satisfy $\phi_1\wedge\phi_2\equiv \bot$,
    then $\W{\phi_1\vee\phi_2}=\W{\phi_1}+\W{\phi_2}$.
\end{proposition}
This property allows us to divide the effort of (weighted) counting a formula into two subproblems,
making practical counting possible.
It is fundamental to the development of WMC,
both theoretically and practically.

\subsection{Stochastic Boolean Satisfiability}\label{sec:prelim_ssat}
Stochastic Boolean satisfiability (SSAT) was initially proposed as a \emph{game against nature}~\cite{game_against_nature},
in which the existential player is playing against the ``nature'' player,
whose actions are decided stochastically.
\begin{definition}[SSAT Syntax]
    An SSAT formula $\Phi=\QQ.\,\phi$ over variables $\vv$ is of the form
    \(
    Q_1 v_1,\allowbreak Q_2 v_2,\allowbreak\ldots,\allowbreak Q_{m+n} v_{m+n}.\,\allowbreak \phi
    \),
    where $\QQ=Q_1 v_1,\allowbreak Q_2 v_2,\allowbreak\ldots,\allowbreak Q_{m+n} v_{m+n}$ is the \emph{quantifier prefix} (\emph{prefix} for short),
    and $\phi$ is the \emph{matrix}.
    Each $Q_i\in\Set{\exists,\R{p}}$,
    and $\phi$ is a quantifier-free Boolean formula over $\vv$.
    The symbol $\R{p}$ denotes a \emph{randomized quantifier},
    where $\R{p} r$ states that variable $r$ evaluates to $\top$ with probability $p$ and $\bot$ with probability $1-p$,
    for $p\in[0,1]$.
    We denote the quantifier of variable $v$ as $Q(v)$,
    i.e.,
    $Q(v_i)=Q_i$,
    and the set of variables to the left of $v$ as $L(v)$,
    i.e.,
    $L(v_i)=\Set{v_j\given j<i}$.
    If $Q(v)=\exists$ (resp.\@ $\Rop$),
    we say that $v$ is an \emph{existential} (resp.\@ \emph{randomized}) variable.
    We write $\ve_{\Phi}$ (resp.\@ $\vr_{\Phi}$) to denote the set of existential (resp.\@ randomized) variables in $\Phi$,
    and label them as $\ve_{\Phi}=\Set{e_1,\dots,e_m}$ and $\vr_{\Phi}=\Set{r_1,\dots,r_n}$.
    We also label the probabilities in the prefix so that each $r_i$ is quantified by $\R{p_i}$,
    and drop the subscript whenever the formula in consideration is clear from the context.
\end{definition}

The satisfying probability of an SSAT formula $\Phi$ is defined recursively by
\begin{itemize}
    \item $\PR{\top}=1$, $\PR{\bot}=0$,
    \item $\PR{\exists v.\, \Phi'}=\max(\PR{\Phi'[\bot/v]},\PR{\Phi'[\top/v]})$, and
    \item $\PR{\R{p} v.\, \Phi'}=(1-p)\cdot\PR{\Phi'[\bot/v]}+p\cdot\PR{\Phi'[\top/v]}$,
\end{itemize}
where $\Phi'$ is the SSAT formula obtained by removing the outermost quantifier of $\Phi$,
i.e.,
$\Phi = Q v.\,\Phi'$.
Given an SSAT formula, 
whenever not specified otherwise,
we assume that the associated computational problem is to compute its satisfying probability.

\section{SSAT Formulas with Signed Weights}\label{sec:SSAT_neg}
Even though the original formulation of SSAT interprets the randomized quantifier $\Rop$ as \emph{random},
it can in fact represent any weighted summation of positive weights by scaling accordingly.
However,
some subtlety arises when considering signed weights.
To see this,
we start by presenting an alternative way of defining the satisfying probability of SSAT formulas,
and then analyze how the two definitions interact with the introduction of signed weights into SSAT.

\subsection{Alternative Definition of SSAT Semantics}\label{sec:two_def}
We recall the definition of \emph{Skolem functions} and \emph{strategies} for SSAT formulas.
\begin{definition}[Skolem Function and Strategy]
    Given an existential variable $e$,
    its \emph{dependency set},
    denoted by $D_{e}$,
    is defined as $L(e)\cap \vr_{\Phi}$.
    A valid \emph{Skolem function} for $e$ is a Boolean function $f_{e}:\Ass{D_{e}}\to \BB$.
    A vector of valid Skolem functions for each existential variable $\FF=(f_{e_1},\dots,f_{e_m})$ is called a \emph{strategy} for $\Phi$.
    The \emph{restriction} of $\Phi$ with respect to $\FF$ is the formula
    \(
    \Phi|_{\FF}=\QQ|_{\FF}.\,\phi|_{\FF}
    \),
    where $\QQ|_{\FF}$ is obtained by removing all existential quantifiers from $\QQ$,
    and $\phi|_{\FF}$ is obtained by iteratively substituting each existential variable $e_i$ with its Skolem function $f_{e_i}$ in $\FF$,
    i.e.,
    $\phi|_{\FF}=\phi[f_{e_1}/e_1][f_{e_2}/e_2]\cdots[f_{e_m}/e_m]$.
\end{definition}
Note that the new formula is essentially a WMC formula with weight function $w(r_i)=p_i$ and $w(\neg r_i)=1-p_i$.
The satisfying probability of $\Phi$ can be given by
\(
\PR{\Phi}=\max_{\FF} \W{\Phi|_{\FF}}
\).
In the sequel,
we refer to the original definition as the \emph{recursive semantics},
and the one introduced here as the \emph{strategy-based semantics}.

The strategy-based semantics is used to generalize SSAT into dependency SSAT~\cite{DSSAT} and to provide a certificate for the satisfying probability of SSAT formulas~\cite{sharpssat}.
We discuss briefly why the two definitions coincide.
Note that each strategy $\FF$ corresponds to an execution of the recursive definition,
except that the existential maximization rule is replaced by the assignment chosen by the strategy.
Since all weights are non-negative,
maximizing locally according to the existential rule will always correspond to a maximizing strategy.%
\footnote{The converse is not always true.
    That is,
    an optimal strategy $\FF$ does not need to follow the rule on every branch.}

\subsection{Introducing Signed Weights}
The syntax of SSAT formulas with signed weights is rather straightforward---we simply replace the randomized quantifier $\R{p}$ with the \emph{weighted-sum} quantifier $\R{w^{\top},w^{\bot}}$ with $w^{\top},w^{\bot}\in\RR\setminus\Set{0}$.%
\footnote{Since a weight of $0$ contributes nothing to the total weight,
    it can be easily simplified.
    We assume that no such weight exists to ease discussion.}
The idea is that $\R{w^{\top},w^{\bot}}v$ denotes assigning $v$ to $\top$ with weight $w^{\top}$ and to $\bot$ with weight $w^{\bot}$.
If $Q(v)=\Rop$,
we say that $v$ is a \emph{weighted} variable.
We write $\vr_{\Phi}$ to denote the set of weighted variables in $\Phi$,
and drop the subscript whenever the formula in consideration is clear from the context.
We label the weighted variables as $r_1,\dots,r_n$ and the weights in the prefix accordingly,
so that $r_i$ is quantified by $\R{w^{\top}_i,w^{\bot}_i}$ for each $1\leq i\leq n$,
and write $w(r_i)\coloneqq w_i^{\top}$ and $w(\neg r_i)\coloneqq w_i^{\bot}$.

We next define the \emph{weight} of an SSAT formula with signed weights.
Using the recursive semantics,
we replace the rule
\(
\PR{\R{p} v.\, \Phi'}=(1-p)\cdot\PR{\Phi'[\bot/v]}+p\cdot\PR{\Phi'[\top/v]}
\)
with
\(
\W[1]{\R{w^{\top},w^{\bot}}\!\! v.\,\Phi'}=w^{\bot}\W[1]{\Phi'[\bot/v]}+w^{\top}\W[1]{\Phi'[\top/v]}
\).
The strategy-based semantics can be used directly without modification,
i.e.,
\(
\W[2]{\Phi}=\max_{\FF}\W{\Phi|_{\FF}}
\).

Note that the equivalence of the two SSAT semantics relies on the fact that local optimality guarantees global optimality due to the non-negative coefficients.
This remains the case if all existential variables precede all weighted variables in the prefix,
i.e.,
when the formula essentially encodes a maximum model counting problem,
since local and global optimality are the same in such a case.
However,
it does not hold in general for SSAT when signed weights are introduced (\cref{ex:two_def_neg}).

We remark that $\W[2]{\cdot}$ can also be defined recursively by introducing a \emph{context} into the definition,
which we call the \emph{context-aware recursive semantics}.
That is,
whether the existential variable is maximizing or minimizing depends on the signs of the weights of the preceding weighted variables.
A formal definition and a proof of equivalence are given in \cref{app:context}.

In the remainder of this paper,
we focus on this semantics for its more intuitive optimization-oriented interpretation,
and leave the (contextless) recursive semantics and its applications as a future direction.
To ease notation,
we simply write $\W{\Phi}$ to denote $\W[2]{\Phi}$.

\section{Properties of SSAT with Signed Weights}\label{sec:properties}
In this section,
we discuss and compare the properties of SSAT formulas with signed weights against standard SSAT and WMC.

\subsection{Decomposability}
One of the major properties used in WMC and SSAT solving is the decomposability of the matrix.
\begin{proposition}[Decomposability of WMC Formulas~\cite{MC}]
    If $\phi=\bigwedge_{i=1}^n\phi_i$ satisfies $\vars(\phi_i)\cap\vars(\phi_j)=\emptyset$ for $i\neq j$,
    then $\W{\phi}=\prod_{i=1}^n\W{\phi_i}$,
    where $\W{\phi_i}$ only considers the weights of $\vars(\phi_i)$.
\end{proposition}
The same proposition also holds for SSAT formulas.
\begin{proposition}[Decomposability of SSAT Formulas~\cite{prime,sharpssat}]
    If $\Phi=\QQ.\,\allowbreak\bigwedge_{i=1}^n\phi_i$ satisfies $\vars(\phi_i)\cap\vars(\phi_j)=\emptyset$ for $i\neq j$,
    then $\PR{\Phi}=\prod_{i=1}^n\PR{\QQ_i.\,\phi_i}$,
    where the prefix $\QQ_i$ is obtained by keeping only the quantifiers for $\vars(\phi_i)$.
\end{proposition}

The property no longer holds for SSAT formulas with signed weights.
Intuitively,
the optimal strategy for an existential variable might be to satisfy the formula under positive weight branches and falsify it under negative weight branches,
which makes it dependent on a weighted variable even if the two variables do not appear in the same part of the formula.
We demonstrate this with a counterexample.

\begin{example}\label{ex:decomposability}
    Let $\Phi=\R{1,-1}x,\exists y.\,y$ be an SSAT formula with signed weights.
    Using the strategy $\FF=(x)$,
    we get $\W{\Phi|_{\FF}}=1$.
    On the other hand,
    decomposing the formula into $\Phi_1=\R{1,-1}x.\,\top$ and $\Phi_2=\exists y.\,y$,
    we get $\W{\Phi_1}=1+(-1)=0$ and $\W{\Phi_2}=1$,
    showing that $\W{\Phi_1}\cdot\W{\Phi_2}=0<1=\W{\Phi|_{\FF}}\leq \W{\Phi}$.
    Here,
    the optimal strategy for $y$ is to satisfy the formula when $x=\top$ and falsify it when $x=\bot$,
    which couples $y$ with $x$ although they occur in different parts of the formula.
\end{example}

\subsection{Unit and Pure Literals}
For SSAT,
many techniques have been proposed to speed up the solving process.
Among them,
\emph{unit propagation} and \emph{pure literal elimination} are the most fundamental ones.

\begin{definition}[Unit and Pure Literal]
    Let $\Phi=\QQ.\,\phi$ be an SSAT formula,
    where $\phi$ is in CNF.
    A literal $l$ is a \emph{unit literal} if $\Set{l}\in \phi$.
    A literal $l$ is a \emph{pure literal} if $\neg l\notin C$ for each $C\in \phi$.
\end{definition}

These special types of literals can be used to simplify the formula.

\begin{proposition}[Unit Propagation and Pure Literal Elimination~\cite{SSAT}]\label{prop:unit_pure}
    Let $\Phi=\QQ.\,\phi$ be an SSAT formula,
    where $\phi$ is in CNF.
    If a literal $l$:
    \begin{enumerate}
        \item is unit, or
        \item is existential and pure,
    \end{enumerate}
    then we can assign $l$ to true and simplify the corresponding formula accordingly.
\end{proposition}

It turns out that,
similar to the case for decomposability,
neither technique is sound when signed weights are allowed,
since the optimal strategy for an existential variable may be to falsify the formula.
\Cref{ex:unit_pure} illustrates this using the formula from \cref{ex:decomposability}.

\begin{example}\label{ex:unit_pure}
    Recall the SSAT formula $\Phi$ in \cref{ex:decomposability}.
    Note that $y$ satisfies both conditions of \cref{prop:unit_pure}.
    However,
    the corresponding strategy $\FF'=(\top)$ has weight
    \(
    \W{\Phi|_{\FF'}}=1+(-1)=0<1=\W{\Phi|_{\FF}}\leq \W{\Phi}
    \).
    Hence, neither technique can be applied in the same way.
\end{example}

\subsection{Tseitin Transformation}
Tseitin transformation~\cite{tseitin} is a technique that efficiently transforms an arbitrary formula into a formula in CNF while preserving the satisfiability by introducing fresh variables corresponding to the internal signals.
It enables simple and effective SAT solver development,
and has been adopted in WMC~\cite{MC} and SSAT solving.
We give a brief introduction to the procedure here.
For simplicity,
we view the formula as a single-output circuit and assume it consists of two-input AND gates and NOT gates only.
The process is done in topological order from the primary inputs to the primary output.
For each AND gate $G(l_1,l_2)$,
a fresh variable $g$ is introduced and the clauses
\[
    (l_1\vee \neg g),(l_2\vee \neg g), (\neg l_1 \vee \neg l_2 \vee g)
\]
are added to the CNF.
For each NOT gate $G(l)$,
we simply associate it with the literal $\neg l$.
Finally,
the unit clause $(o)$ is added to the CNF,
where $o$ is the literal associated with the output gate.

For SSAT,
each Tseitin variable $g$ is existentially quantified in the innermost level.
For WMC,
each Tseitin variable $g$ has weight $1$ in both polarities.
Since the CNF is only satisfied when $g=l_1\wedge l_2$,
the existential approach essentially forces the Skolem function of $g$ to be $l_1\wedge l_2$.
On the other hand,
the approach taken by WMC can be thought of as summing over all assignments that satisfy $g=l_1\wedge l_2$.

For SSAT with signed weights,
the first approach no longer works,
since it may be beneficial to purposefully falsify the formula on branches with negative weights.
The second approach,
on the other hand,
can be lifted to SSAT with signed weights without modification.

\section{Conversion to Standard SSAT}\label{sec:conversion}
Instead of developing a dedicated solver,
we propose to convert SSAT formulas with signed weights back to standard SSAT and solve them with off-the-shelf SSAT solvers.
This approach enables the practical solving of SSAT formulas with signed weights to benefit from both existing and future potential improvements in SSAT solving.
In this section,
we demonstrate how to convert an SSAT formula with signed weights into a standard one.
We start with a simplified case and work our way towards the general case.

\subsection{Simplified Case}
As a starting point,
we consider a special type of formula.
Given a standard SSAT formula $\Phi=\QQ.\,\phi$ over variables $\vv$,
let $z\notin \vv$ be a fresh variable.
We consider the SSAT formula with signed weights
\(
\Phi'=\QQ'.\,\phi=\QQ,\R{-\frac{1}{2},-\frac{1}{2}} z.\,\phi
\).
Note that the set of strategies remains the same.
Let $\Phi''=\QQ.\,\neg\phi$ be a standard SSAT formula.
Again,
the set of strategies for $\Phi''$ is the same as that for $\Phi$ and $\Phi'$.
We now show that the weight of $\Phi'$ can be computed using the satisfying probability of $\Phi''$ under any strategy.
The intuition is that,
given a fixed strategy $\FF$,
every assignment to the weighted variables either satisfies $\phi|_{\FF}$ or $\neg\phi|_{\FF}$.
Since $\Phi'$ is constructed so that every branch contributes negatively to the total weight,
we can compute it by subtracting the weight of $\top$ from that of $\neg \phi$.
This is formally stated in \cref{prop:conv_simple}.
The proof can be found in \cref{app:proof_conv_simple}.

\begin{proposition}\label{prop:conv_simple}
    Given any strategy $\FF$,
    the formulas $\Phi'$ and $\Phi''$ satisfy $\W{\Phi'|_{\FF}}=\PR{\Phi''|_{\FF}}-1$.
\end{proposition}

Taking the maximum over $\FF$ on both sides gives
\(
\W{\Phi'}=\max_{\FF}\W{\Phi'|_{\FF}}=\max_{\FF}\PR{\Phi''|_{\FF}}-1=\PR{\Phi''}-1
\),
which shows that the weight of $\Phi'$ can be easily computed from the satisfying probability of $\Phi''$.
The idea behind this conversion is that the strategy $\FF$ aims to minimize the total weight of satisfying assignments in $\phi|_{\FF}$,
which is equivalent to maximizing the total weight of satisfying assignments in $\neg \phi|_{\FF}$.

\subsection{The General Case}
In general,
different assignments may have weights of different signs.
It is thus impossible to simply negate the matrix and count accordingly.
Instead,
the goal of the existential strategy is roughly to satisfy as many assignments with positive weights and as few assignments with negative weights as possible simultaneously.

To combine the two goals,
we have to encode the sign of the weights of assignments into the matrix.
For each weighted variable $r_i$,
let $\psi_i$ denote the condition where $r_i$ is assigned a negative weight.
That is,
\[
    \psi_i=\begin{dcases*}
        \bot     & if $w_i^{\top}> 0$ and $w_i^{\bot}> 0$ \\
        r_i      & if $w_i^{\top}< 0$ and $w_i^{\bot}> 0$ \\
        \neg r_i & if $w_i^{\top}> 0$ and $w_i^{\bot}< 0$ \\
        \top     & otherwise.
    \end{dcases*}
\]
The formula $\psi=\bigoplus_{i=1}^{n} \psi_i$
over $\vr$ then encodes all the branches with negative weights,
as formally stated in \cref{prop:neg_branch}.
This encodes symbolically the conditions where the ``$\min$'' context occurs in the context-aware recursive semantics (\cref{app:context}).

\begin{proposition}\label{prop:neg_branch}
    Given an SSAT formula $\Phi$ with signed weights,
    let $\psi$ be defined as above.
    Then,
    for any assignment $\alpha\in\Ass{\vr}$,
    $\psi[\alpha]\equiv\top$ if and only if $\prod_{l\in\alpha}w(l)<0$.
\end{proposition}
\begin{proof}
    Simply observe that $\prod_{l\in\alpha}w(l)<0$ if and only if there is an odd number of literals with negative weight,
    which is exactly what $\psi$ encodes.
\end{proof}

Using $\psi$,
we can decompose $\phi$ into two disjoint parts---$\psi\wedge\phi$ and $\neg\psi\wedge \phi$.
In addition,
we introduce the notation $\tilde{\QQ}$ to denote the prefix obtained by replacing each quantifier $\R{w_i^{\top},w_i^{\bot}}r_i$ with $\R{\Abs{w_i^{\top}},\Abs{w_i^{\bot}}}r_i$,
which makes every weight positive.

We now have the appropriate tools to consider the general conversion,
as stated in \cref{thm:conversion}.
The proof can be found in \cref{app:proof_conversion}.

\begin{theorem}\label{thm:conversion}
    Let $\Phi=\QQ.\,\phi$ be an SSAT formula with signed weights and $\FF$ be a strategy for $\Phi$.
    We have $\W{\Phi|_{\FF}}=\W{\tilde{\QQ}|_{\FF}.\,\Paren*{\psi\oplus\phi}|_{\FF}}-\W{\tilde{\QQ}|_{\FF}.\,\psi}$.
\end{theorem}

We remark that $\W{\tilde{\QQ}|_{\FF}.\,\psi}$ is purely counting and is thus independent of the choice of $\FF$.
We rewrite it as $\W{\tilde{\QQ}|_{\FF_0}.\,\psi}$ for an arbitrary strategy $\FF_0$ to denote its independence from $\FF$.
Moreover,
since $\psi$ is an XOR of literals and constants,
$\W{\tilde{\QQ}|_{\FF_0}.\,\psi}$ can be computed in linear time,
as shown in \cref{prop:xor_counting}.
The proof can be found in \cref{app:proof_xor_counting}.
\begin{proposition}\label{prop:xor_counting}
    Let $\psi=\bigoplus_{i=1}^k l_i$ be a Boolean formula consisting of the exclusive-or of $k$ literals over distinct variables,
    and let $w$ be a weight function.
    Then,
    the weighted model count of $\psi$ can be computed in time $O(k)$.
\end{proposition}

Taking the maximum over $\FF$ on both sides of \cref{thm:conversion},
we get
\[
    \underbrace{\max_{\FF}\W{\Phi|_{\FF}}}_{\W{\Phi}}=\underbrace{\max_{\FF}\W{\tilde{\QQ}|_{\FF}.\,\Paren*{\psi\oplus\phi}|_{\FF}}}_{\W{\tilde{\QQ}.\,\Paren*{\psi\oplus\phi}}}-\underbrace{\W{\tilde{\QQ}|_{\FF_0}.\,\psi}}_{\text{linear time WMC}}.
\]
Finally,
since every weight in $\tilde{\QQ}$ is positive,
we can normalize it into a valid prefix $\bar{\QQ}$ for standard SSAT
by replacing each $\R{\Abs{w_i^{\top}},\Abs{w_i^{\bot}}}r_i$ with the randomized quantifier $\R{p_i}r_i$,
where $p_i\coloneqq\frac{\Abs{w_i^{\top}}}{\Abs{w_i^{\top}}+\Abs{w_i^{\bot}}}$,
and scaling the final result by $\prod_{i=1}^n\Paren*{\Abs{w_i^{\top}}+\Abs{w_i^{\bot}}}$.

\begin{corollary}
    Given an SSAT formula $\Phi$ with signed weights,
    we can construct in linear time the standard SSAT formula $\bar\Phi\coloneqq\bar{\QQ}.\,\Paren*{\psi\oplus\phi}$ such that
    \(
    \W{\Phi}=a\PR{\bar\Phi}+b
    \),
    where $a\coloneqq\prod_{i=1}^n\Paren*{\Abs{w_i^{\top}}+\Abs{w_i^{\bot}}}$ and $b\coloneqq-\W{\tilde{\QQ}|_{\FF_0}.\,\psi}$
    can both be computed in linear time.
\end{corollary}

In optimization literature,
such a reduction is referred to as an \emph{affine reduction}~\cite{affine_red},
which is a special case of \emph{metric reductions}~\cite{metric_red}.
We remark that the set of strategies is preserved through the conversion,
and that \cref{thm:conversion} holds for any arbitrary strategy.
This means that if an SSAT solver is capable of strategy generation,
such as \tool{SharpSSAT}~\cite{sharpssat},
the generated strategy for the converted formula is also an optimal strategy for the original formula.
Moreover,
if a suboptimal strategy is found,
it can also serve as a suboptimal solution to the original problem.

We make remarks on the practical aspect of solving the transformed formula $\bar\Phi$.
In the literature,
the XOR of a set of literals is referred to as an \emph{XOR clause},
and the conjunction of a CNF formula with a set of XOR clauses,
referred to as the CNF-XOR format,
has been considered in the context of SAT~\cite{cryptominisat} and WMC~\cite{ApproxMC_CNF-XOR},
which deal with the XOR constraints efficiently via Gauss--Jordan elimination.
In our transformation,
however,
the resulting matrix $\psi\oplus \phi$ modifies the original matrix $\phi$ by XORing it with an XOR clause,
as opposed to conjoining it.
That is,
the XOR clause is not a constraint,
but rather encodes when the original matrix is negated.
Hence,
existing techniques for CNF-XOR solving do not apply.
Moreover,
even if the original formula is in CNF,
the resulting formula will not be in CNF,
and thus,
it takes an additional Tseitin transformation for CNF-based SSAT solvers to solve the formula.

We conclude the section with an example showcasing the transformation.

\begin{example}\label{ex:conversion}
    Let
    \(
    \Phi=\QQ.\,\phi=\R{1,-1} r_1, \exists e_1,\R{-2,3} r_2.\, e_1\vee r_2
    \)
    be an SSAT formula with signed weights.
    To convert it into a standard SSAT formula,
    we first construct $\psi(r_1,r_2)=\neg r_1 \oplus r_2$.
    The formula can thus be rewritten as
    \(
    \tilde{\QQ}.\,\Paren*{\psi\oplus\phi}=\R{1,1} r_1, \exists e_1,\R{2,3} r_2.\, \neg r_1 \oplus r_2\oplus\Paren*{e_1\vee r_2}
    \).
    Finally,
    we scale the weights of $r_1$ by $\frac{1}{1+1}$ and the weights of $r_2$ by $\frac{1}{2+3}$ and get
    \(
    \bar\Phi=\bar{\QQ}.\,\Paren*{\psi\oplus\phi}=\R{\frac{1}{2}} r_1, \exists e_1,\R{\frac{2}{5}} r_2.\, \neg r_1 \oplus r_2\oplus\Paren*{e_1\vee r_2}
    \),
    which is a standard SSAT formula satisfying
    \(
    \W{\Phi}=2\cdot 5\cdot \PR{\bar\Phi}-\W{\R{1,1} r_1,\R{2,3} r_2.\,\neg r_1\oplus r_2}
    \).
\end{example}

Observe that
\begin{parenenum}
    \item $\phi$ is decomposable, while (the Tseitin encoding of) $\psi\oplus\phi$ is not, and that
    \item $e_1$ is a pure literal in $\Phi$ but not in (the Tseitin encoding of) $\bar\Phi$.
\end{parenenum}
These match our observations in \cref{sec:properties}.
Indeed,
since the techniques are applicable in standard SSAT but not when signed weights are introduced,
any conversion from SSAT formulas with signed weights into standard SSAT must destroy such structures.
\Cref{app:ex} verifies the correctness of the transformation by expanding the formula into trees.

\section{Applications}\label{sec:application}
In this section,
we demonstrate two potential applications for SSAT with signed weights in the context of security analysis and privacy verification.
Experiments on these applications are reported in \cref{sec:exp}.

\subsection{Security Analysis of Randomly Mapped Cache}\label{sec:application_CaSA}
\Citet{CaSA} proposed
a cache-based side-channel attack model to reveal the weakness of a randomly mapped cache.
Using the difference in cache access latency,
the attacker may detect whether certain addresses have been accessed by the victim program,
thereby revealing sensitive information.
The addresses accessed by the victim program are split into \emph{transmitter addresses},
which are accessed only under certain sensitive secret values,
and \emph{carrier addresses},
which are accessed regardless of the secret.
The attack model runs in two phases:
First,
a set of addresses called the receiver set that are potentially mapped to the same cache lines as the transmitter addresses is generated.
Then,
the attacker repeatedly inserts the receiver set into the cache and invokes the victim program,
and then accesses the receiver set again.
If the victim program accessed a particular address,
then the receiver addresses that are mapped to the same cache line may be evicted from the cache,
leading to longer latency.
In this case,
we say that the receiver address \emph{observes} a \emph{modulation}.
The attacker then infers the secret from the difference in the distributions of observed modulations.
\emph{Randomly mapped cache}~\cite{random_cache} was proposed to tackle this attack by using multiple sets of hash functions and randomly selecting one of them to map a missed address.
While this makes it harder for attackers to generate a strong receiver set,
\citet{CaSA} discovered that, by spending more resources in the second phase of the attack,
it is still possible to attack a randomly mapped cache.

Consider the case where the attacker wants to find out a secret bit $b$,
whose value influences the addresses that the victim program will access.
Let the random variable $X$ denote the number of receiver addresses observing a modulation.
One crucial step of the analysis by \citet{CaSA} involves calculating the cumulative distribution function of $X$ under different secret values,
and finding out some $n_{\max}$ that maximizes the difference
\(
\PR{X\leq n_{\max}\given b=1}-\PR{X\leq n_{\max}\given b=0}
\).
\Citet{CaSA} adopt an estimation based on either the first few terms of the inclusion--exclusion principle or random simulation.
We can instead model this step directly using SSAT with signed weights to achieve an exact value.
The encoding details can be found in \cref{app:encoding_CaSA}.

\begin{table}[t]
    \centering
    \begin{subtable}[b]{0.5\linewidth}
        \centering\small$\begin{array}{CCCC}
                \toprule
                      & \multicolumn{3}{c}{o}             \\
                \cmidrule{2-4}
                D     & 0                     & 1   & 2   \\
                \midrule
                (0,0) & 1/4                   & 1/2 & 1/4 \\
                (0,1) & 0                     & 1/2 & 1/2 \\
                (1,1) & 0                     & 0   & 1   \\
                (1,0) & 0                     & 1/2 & 1/2 \\
                \bottomrule
            \end{array}$
        \caption{Probability of $\MM_1$}
    \end{subtable}%
    \begin{subtable}[b]{0.5\linewidth}
        {\centering\small$\begin{array}{CCCC}
                    \toprule
                          & \multicolumn{3}{c}{o}              \\
                    \cmidrule{2-4}
                    D     & 0                     & 1   & 2    \\
                    \midrule
                    (0,0) & 9/16                  & 3/8 & 1/16 \\
                    (0,1) & 3/16                  & 5/8 & 3/16 \\
                    (1,1) & 1/16                  & 3/8 & 9/16 \\
                    (1,0) & 3/16                  & 5/8 & 3/16 \\
                    \bottomrule
                \end{array}$}%
        \caption{Probability of $\MM_2$}
    \end{subtable}%
    \caption{Probability table of $\MM_1$ and $\MM_2$.}\label{table:prob_DP}
\end{table}

\subsection{Differential Privacy}\label{sec:application_DP}
\emph{Differential privacy}~\cite{DP} is a widely adopted concept for capturing the tradeoff between privacy and accuracy in data collection and sharing.
By introducing randomness into the mechanism,
organizations can collect and share sensitive data with a provable bound on the information leak of any individual.
To formally verify the privacy claim of a particular scheme,
automated formal proof and counterexample generation have been the focus of study~\cite{DP_survey,DipApprox,audit}.

\Citet{DP_complexity_loopless} considers the verification problem of differential privacy of loopless Boolean programs,
which can equivalently be defined as the differential privacy of a probabilistic circuit.
They show that the problem is $\conpt^{\sharppt}$-complete.
We demonstrate the idea with an example.

Suppose a survey on the ratio supporting a certain policy among $n$ people is conducted.
The goal is to publish the overall support data without revealing individual preference,
even when all the other data becomes known.
Consider the following two protocols:
\begin{description}
    \item[$\MM_1$] Before answering the question, each person flips a coin. If it lands on heads, they must answer yes. Otherwise, they answer truthfully.
    \item[$\MM_2$] Before answering the question, each person flips two coins. If both flips land on heads (resp., tails), they must answer yes (resp., no).
          Otherwise, they answer truthfully.
\end{description}
In both cases,
we can estimate the number of people who support the policy based on the outcome using simple statistical inference.

We now show how the protocols perform under the differential privacy framework.
Given a possible outcome $o$ and two \emph{adjacent} data sets $D$ and $D'$,
i.e.,
differing only in one person's data,
the information leak is defined as the ratio between $\PR{\MM_i(D)=o}$ and $\PR{\MM_i(D')=o}$.
That is,
how much the probability of obtaining the outcome $o$ changes when your data is changed.
The protocol is then assessed by the maximum information leak among all possible data sets and outcomes.
Formally,
a protocol $\MM$ is $\epsilon$-differentially private if $\PR{\MM(D)=o}\leq \exp(\epsilon)\PR{\MM(D')=o}$ for all adjacent data sets $D,D'$ and all outcomes $o$.
Throughout the paper,
we use the ratio $\exp(\epsilon)$ directly to ease discussion.

\begin{table*}[t]
    \centering
    \setlength{\tabcolsep}{1mm}
    \sisetup{round-mode=places,round-precision=1}
    \begin{tabular}{lrrrrrrrrrrrrrr}
        \toprule
        & \multicolumn{2}{c}{Ref} & \multicolumn{3}{c}{$k=1$} & \multicolumn{3}{c}{$k=2$} & \multicolumn{3}{c}{$k=4$} & \multicolumn{3}{c}{$k=8$} \\
        \cmidrule(lr){2-3}
        \cmidrule(lr){4-6}
        \cmidrule(lr){7-9}
        \cmidrule(lr){10-12}
        \cmidrule(lr){13-15}
        Solver & \# & PAR2 & \# & PAR2 & Ratio & \# & PAR2 & Ratio & \# & PAR2 & Ratio & \# & PAR2 & Ratio \\
        \midrule
        \tool{SharpSSAT} & 30 & \num{881.2} & 57 & \num{949.8} & 1.32 & 54 & \num{1002.8} & 1.96 & 50 & \num{1082.6} & 3.03 & 47 & \num{1136.8} & 5.68 \\
        \tool{ClauSSat} & 14 & \num{1519.9} & 30 & \num{1487.5} & 1.18 & 24 & \num{1578.4} & 2.18 & 22 & \num{1618.1} & 4.35 & 20 & \num{1656.7} & 8.08 \\
        \tool{ElimSSAT} & 51 & \num{92.9} & 100 & \num{113.9} & 1.03 & 102 & \num{77.6} & 1.07 & 102 & \num{79.3} & 1.10 & 102 & \num{78.8} & 1.12 \\
        \bottomrule
    \end{tabular}
    \caption{Results for the experiment on the impact of signed weights.
        ``Ref'' denotes the reference formulas without signed weights;
        $k$ denotes the number of variables with quantifier $\R{\frac{1}{2},-\frac{1}{2}}$;
        ``\#'' denotes the number of solved formulas (out of 53 for ``Ref'' and 106 for the rest, i.e., $k=1,2,4,8$);
        PAR2 the PAR2 score in seconds;
        and ``Ratio'' denotes the median slowdown of the signed formulas against the reference ones.}
    \label{table:exp_impact}
\end{table*}

\begin{table*}[t]
    \centering
    \setlength{\tabcolsep}{1mm}
    \begin{tabular}{rrrrrrrrrrrrrr}
        \toprule
        \multicolumn{2}{c}{Ref} & \multicolumn{3}{c}{$k=1$} & \multicolumn{3}{c}{$k=2$} & \multicolumn{3}{c}{$k=4$} & \multicolumn{3}{c}{$k=8$} \\
        \cmidrule(lr){1-2}
        \cmidrule(lr){3-5}
        \cmidrule(lr){6-8}
        \cmidrule(lr){9-11}
        \cmidrule(lr){12-14}
        \# & PAR2 & \# & PAR2 & Ratio & \# & PAR2 & Ratio & \# & PAR2 & Ratio & \# & PAR2 & Ratio \\
        \midrule
        45 & \num{91.7} & 80 & \num{488.9} & 3.89 & 79 & \num{511.7} & 3.95 & 81 & \num{483.8} & 3.97 & 52 & \num{652.5} & 4.81 \\
        \bottomrule
    \end{tabular}
    \caption{Results of \tool{ElimSSAT} on E-MAJSAT planning formulas without compact BDDs.
        ``Ref'' denotes the reference formulas without signed weights;
        $k$ denotes the number of variables with quantifier $\R{\frac{1}{2},-\frac{1}{2}}$;
        ``\#'' denotes the number of solved formulas (out of 45 for ``Ref'', 90 for $k\leq 4$, and 63 for $k=8$);
        PAR2 the PAR2 score in seconds;
        and ``Ratio'' denotes the median slowdown of the signed formulas against the reference ones.}
    \label{table:exp_noBDD}
\end{table*}

\begin{table*}[t]
    \centering
    \setlength{\tabcolsep}{1mm}
    \sisetup{round-mode=places,round-precision=3}
    \begin{tabular}{rrrrrrrrrrrrrrrrr}
        \toprule
        \multicolumn{5}{c}{Configuration} & \multicolumn{4}{c}{Formula Statistics} & \multicolumn{2}{c}{\tool{Sh.}} & \multicolumn{2}{c}{\tool{Cl.}} & \multicolumn{2}{c}{\tool{El.}} & \multicolumn{2}{c}{\tool{d4M.\textsuperscript{*}}} \\
        \cmidrule(lr){1-5}
        \cmidrule(lr){6-9}
        \cmidrule(lr){10-11}
        \cmidrule(lr){12-13}
        \cmidrule(lr){14-15}
        \cmidrule(lr){16-17}
        $\Abs{T}$ & $\Abs{C}$ & $\Abs{R}$ & G & S & $\exists$ & $\Rop$ & Tsei. & Cls. & \# & PAR2 & \# & PAR2 & \# & PAR2 & \# & PAR2 \\
        \midrule
        4 & 4 & 6 & 3 & 16 & 3.0 & 25.9 & 26.6 & 157.4 & 10 & \num{0.0295847} & 10 & \num{1.4375} & 10 & \num{0.12615} & 10 & \num{0.0527622} \\
        6 & 6 & 12 & 4 & 32 & 4.0 & 53.1 & 83.2 & 422.8 & 10 & \num{17.1231} & 0 & 2000 & 10 & \num{1.24578} & 10 & \num{0.118237} \\
        8 & 8 & 26 & 5 & 64 & 5.0 & 141.8 & 244.0 & 1181.7 & 0 & 2000 & 0 & 2000 & 0 & 2000 & 10 & \num{75.4632} \\
        \bottomrule
    \end{tabular}
    \caption{Results for the randomly mapped cache experiment (ten instances per configuration).
        ``$\Abs{T}$,'' ``$\Abs{C}$,'' and ``$\Abs{R}$'' denote the number of transmitter, carrier, and receiver addresses;
        ``G'' and ``S'' denote the number of hash groups and the number of hash sets per group;
        ``$\exists$,'' ``$\Rop$,'' and ``Tsei.\@'' denote the average number of existential, weighted, and Tseitin variables;
        and ``Cls.\@'' denotes the average number of clauses.
        ``\#'' is the number of solved instances and PAR2 the PAR2 score in seconds.
        \tool{Sh.}, \tool{Cl.}, \tool{El.}, and \tool{d4M.\textsuperscript{*}} denote \tool{SharpSSAT}, \tool{ClauSSat}, \tool{ElimSSAT}, and \tool{d4Max\textsuperscript{*}},
        respectively.}
    \label{table:exp_CaSA}
\end{table*}

The probability of each outcome under all possible data sets for $n=2$ is summarized in \cref{table:prob_DP}.
Note that for $\MM_1$,
the ratio is unbounded,
i.e.,
the protocol is not differentially private.
For $\MM_2$,
the ratio is at most $3$.
In general,
the probability that a certain outcome appears can be determined using weighted model counting,
and thus whether a ratio is attained can be decided using SSAT with signed weights.

\section{Experimental Results}\label{sec:exp}
Since this work is the first to propose and provide a decision procedure for SSAT with signed weights,
we conducted three preliminary experiments.
The first examines how signed weights affect the difficulty of SSAT solving
by comparing formulas that differ only in the signs of some weights
(\cref{sec:exp_impact}).
The second and third encode the two applications discussed in \cref{sec:application} as a proof of concept:
the security analysis of randomly mapped cache and the verification of differential privacy.

\paragraph{Setup.}
We used three SSAT solvers with different solving paradigms:
the search-based \tool{SharpSSAT}~\cite{sharpssat},
the clause-selection-based \tool{ClauSSat}~\cite{claussat} with the default options (\texttt{-sguwc}),
and the quantifier-elimination-based \tool{ElimSSAT}~\cite{elimssat}.%
\footnote{Available at \url{https://github.com/NTU-ALComLab/SharpSSAT}, \url{https://github.com/NTU-ALComLab/ClauSSat}, and \url{https://github.com/NTU-ALComLab/elimssat}.}
For the randomly mapped cache experiment,
we additionally used \tool{d4Max\textsuperscript{*}}~\cite{QuokkaSharp},%
\footnote{Available at \url{https://github.com/jm62300/d4}.
We refer to it as \tool{d4Max\textsuperscript{*}} to avoid confusion with the standard version of the tool,
which does not support negative weights.}
since the resulting SSAT formula is essentially a maximum model counting one,
and it satisfies the condition that every existential assignment has a non-negative model count~\cite{quokka_private}.
All experiments were performed on a Linux machine with an Intel i9-12900 CPU and \qty{128}{\giga\byte} RAM.
Each run was pinned to a dedicated performance core,
with four runs in parallel,
and a time limit of \qty{1000}{\second} and a memory limit of \qty{16}{\giga\byte} were imposed on each run.
We report the number of solved instances and the PAR2 score,
i.e.,
the penalized average runtime where each unsolved instance (timeout, memory-out, or solver failure) is penalized by twice the time limit.
All answers were cross-checked among the solvers.

For the two applications,
the matrix is constructed with \tool{PyBoolector}~\cite{boolector}
as an and-inverter graph and converted into CNF using \tool{abc}~\cite{abc}.
Since all three SSAT solvers only accept CNF input,
both the original matrix $\phi$ and the transformed matrix $\psi\oplus\phi$
are converted into CNF by Tseitin transformation,
where the XOR clause $\psi$ in \cref{thm:conversion} is decomposed into two-input XOR gates.

\subsection{Impact of Introducing Signed Weights to SSAT}\label{sec:exp_impact}
To isolate the effect of signed weights,
we compare formulas that are identical except for the signs of some weights.
As discussed in \cref{sec:conversion},
the converted matrix $\psi\oplus\phi$ is not in CNF even if $\phi$ is,
and converting it back to CNF requires a Tseitin variable for every clause of $\phi$.
Since existing SSAT benchmarks are generated to suit CNF-based solvers,
we instead construct formulas from circuits,
for which $\phi$ is naturally represented by a single output,
so that both $\phi$ and $\psi\oplus\phi$ undergo Tseitin transformation once.

\paragraph{Benchmarks.}
We took 10 combinational circuits from the ISCAS'85 benchmark set~\cite{ISCAS85}.
For each circuit,
we generated three candidate matrix circuits by selecting one output,
taking the conjunction of two or three outputs,
and taking the XOR of two outputs.
To form our reference SSAT formulas,
we assigned prefixes to these candidate matrix circuits.
We considered three quantification structures---random--exist (RE), random--exist--random (RER), and random--exist--random--exist (RERE).
The input variables of a matrix circuit were shuffled and split evenly among the quantification blocks.
Each randomized variable had quantifier $\R{\frac{1}{2}}$.
For each reference formula,
we generated its signed variants by randomly choosing $k\in\{1,2,4,8\}$ randomized variables to have the quantifier $\R{\frac{1}{2},-\frac{1}{2}}$,
with two variants for each $k$.
Reference formulas that were trivial for all solvers (solved within \qty{0.5}{\second}),
unsolved by all solvers within the time limit,
or had satisfying probability exactly $0$ or $1$ were discarded together with their signed variants,
leaving 53 reference formulas (10 RE, 26 RER, and 17 RERE).
The matrix circuits of the reference SSAT formulas and those of the SSAT formulas converted from the signed variants were then encoded into CNF by Tseitin transformation before being passed to the SSAT solvers.
Details are given in \cref{app:exp_impact}.

\paragraph{Results.}
The results are summarized in \cref{table:exp_impact}.
For each solver and each $k$,
we also report the median slowdown:
we compute the ratio between the PAR2 scores of the two formulas with signed weights (averaged geometrically) and that of the reference formula,
and take the median over the reference formulas for which at least one of the three formulas is solved.

Both \tool{SharpSSAT} and \tool{ClauSSat} are clearly affected:
\tool{SharpSSAT} solves 30 of the 53 reference formulas,
but fewer and fewer formulas with signed weights as $k$ grows,
with a median slowdown growing from $1.32\times$ for $k=1$ to $5.68\times$ for $k=8$.
All of its unsolved instances are memory-outs.
\tool{ClauSSat} times out on most formulas regardless of the weights,
and shows a similar trend to \tool{SharpSSAT}:
it solves fewer formulas as $k$ grows,
with a median slowdown growing from $1.18\times$ for $k=1$ to $8.08\times$ for $k=8$.
As discussed in \cref{sec:properties},
several structural properties exploitable in SSAT solving cannot be used when signed weights are present,
and such structures may be destroyed by the transformation.
As both solvers perform simplifications based on these properties,
their slowdowns are consistent with this observation.

In contrast,
\tool{ElimSSAT} is only marginally affected,
with a median slowdown of $1.03\times$ for $k=1$ and $1.12\times$ for $k=8$;
it solves all but 20 of the 477 formulas,
18 of which are derived from the multiplier circuit (c6288).
Nearly all formulas in this experiment are solved using binary decision diagrams (BDDs),
where the transformed and original formulas differ only by the XOR with $\psi$.

When BDDs cannot be built,
\tool{ElimSSAT} resorts to Boolean functional synthesis on and-inverter graphs~\cite{elimssat}.
We performed additional experiments to test the effect of signed weights on \tool{ElimSSAT} when BDDs cannot be built.
To do this,
we took the E-MAJSAT planning families ToiletA and conformant from the benchmark set of \tool{ClauSSat}~\cite{claussat},
which are used by \citet{elimssat}.
These formulas are in CNF,
so we first represent the matrix by a single output
($c_i\leftrightarrow C_i$ for each clause $C_i$ and $o\leftrightarrow\bigwedge_i c_i$, with all new variables existentially quantified in the innermost block);
the reference formula asserts $o$ and has the same satisfying probability as the original formula.
This ensures that the additional Tseitin transformation is performed on both the reference and the signed formulas.
We kept the 45 formulas (41 ToiletA and 4 conformant) for which \tool{ElimSSAT} cannot build a BDD at any stage and still solves the reference formula.
They have 6 to 10 randomized variables and \num{1278} to \num{13137} clauses.
Formulas with signed weights were derived similarly.%
\footnote{$k=8$ skipped when fewer than $8$ randomized variables exist,
and only one signed formula is generated when there are exactly $8$.}

As shown in \cref{table:exp_noBDD},
every formula with signed weights is solved more slowly than its reference formula,
with a median slowdown of $3.89\times$ already for $k=1$.
This shows that the AIG-based quantifier elimination method is also heavily impacted by the introduction of signed weights.

Overall,
SSAT formulas with signed weights remain practically solvable,
but they pose a significant challenge to all tested SSAT solvers,
except for \tool{ElimSSAT} when BDDs can be built.
\subsection{Randomly Mapped Cache}\label{sec:exp_CaSA}

For the analysis of randomly mapped cache,
we considered three configurations of varying numbers of transmitter, carrier, and receiver addresses,
as well as the number of hash groups and hash sets.
For each configuration,
we randomly generated ten \emph{subchannel mapping graphs}~\cite{CaSA},
which describe how addresses map to cache sets under each hash group,
and encoded the corresponding maximization problem discussed in \cref{sec:application_CaSA} using SSAT with signed weights.
Receiver sets were constructed using the attacker's preprocessing strategy,
and instances that do not admit a sufficient number of receivers were discarded.
The results are summarized in \cref{table:exp_CaSA}.

\tool{d4Max\textsuperscript{*}} clearly outperforms the SSAT solvers except on the smallest configuration,
where
all tools finish within \qty{1.5}{\second} on average,
with \tool{SharpSSAT} being the fastest.
All three SSAT solvers fail on the largest configuration;
on the medium-sized one,
\tool{ElimSSAT} is the fastest,
where BDD is successfully built for all ten instances;
\tool{SharpSSAT} solves all instances with an average running time of \qty{17}{\second};
\tool{ClauSSat} times out on all instances.

The superiority of \tool{d4Max\textsuperscript{*}} is expected:
our encoding supports a more general formulation with signed weights,
whereas \tool{d4Max\textsuperscript{*}} operates on a more restricted problem class,
whose non-negativity assumption allows it to prune the search space in ways that are unsound in general.
The results,
therefore,
reflect a trade-off between generality and performance.

\subsection{Differential Privacy}\label{sec:exp_DP}
\begin{table*}[t]
    \centering
    \setlength{\tabcolsep}{1mm}
    \sisetup{round-mode=places,round-precision=2}
    \begin{tabular}{rrrrrrrrrrrrr}
        \toprule
         & \multicolumn{6}{c}{$\mathcal{M}_1$} & \multicolumn{6}{c}{$\mathcal{M}_2$} \\
        \cmidrule(lr){2-7}
        \cmidrule(lr){8-13}
        $n$ & $\Rop$ & Cls. & \tool{Sh.} & \tool{Cl.} & \tool{El.} & Ratio & $\Rop$ & Cls. & \tool{Sh.} & \tool{Cl.} & \tool{El.} & Ratio \\
        \midrule
        1 & 2 & 12 & \num{0.020471} & \num{0.302433} & \num{0.070862} & $>3$ & 3 & 24 & \num{0.010412} & \num{0.12124} & \num{0.121151} & $\leq 3$ \\
        2 & 3 & 33 & \num{0.010448} & \num{0.252319} & \num{0.070901} & $>3$ & 5 & 44 & \num{0.020622} & \num{0.312845} & \num{0.121322} & $\leq 3$ \\
        3 & 4 & 62 & \num{0.020446} & \num{0.484224} & \num{0.080881} & $>3$ & 7 & 74 & \num{0.020666} & \num{0.716209} & \num{0.131594} & $\leq 3$ \\
        4 & 5 & 91 & \num{0.020434} & \num{1.68369} & \num{0.090927} & $>3$ & 9 & 106 & \num{0.030682} & \num{2.70273} & \num{0.161882} & $\leq 3$ \\
        5 & 6 & 130 & \num{0.010389} & \num{3.9318} & \num{0.111136} & $>3$ & 11 & 149 & \num{0.071049} & \num{9.66913} & \num{0.232546} & $\leq 3$ \\
        6 & 7 & 163 & \num{0.030505} & \num{8.3176} & \num{0.17156} & $>3$ & 13 & 182 & \num{0.242628} & \num{40.1853} & \num{0.373756} & $\leq 3$ \\
        7 & 8 & 194 & \num{0.060706} & \num{18.6953} & \num{0.191608} & $>3$ & 15 & 220 & \num{1.00037} & \num{263.649} & \num{0.494232} & $\leq 3$ \\
        8 & 9 & 237 & \num{0.161359} & \num{72.7856} & \num{0.262035} & $>3$ & 17 & 264 & \num{6.12848} & TO & \num{0.84792} & $\leq 3$ \\
        9 & 10 & 294 & \num{0.563774} & \num{195.683} & \num{0.58407} & $>3$ & 19 & 324 & \num{31.4043} & TO & \num{1.13108} & $\leq 3$ \\
        10 & 11 & 341 & \num{1.65065} & \num{611.249} & \num{0.473513} & $>3$ & 21 & 376 & \num{59.8047} & TO & \num{1.71479} & $\leq 3$ \\
        11 & 12 & 386 & \num{5.38541} & TO & \num{0.483546} & $>3$ & 23 & 422 & MO & TO & \num{3.17031} & $\leq 3$ \\
        12 & 13 & 433 & \num{12.9072} & TO & \num{0.855366} & $>3$ & 25 & 475 & MO & TO & \num{3.21993} & $\leq 3$ \\
        13 & 14 & 480 & \num{36.552} & TO & \num{0.664473} & $>3$ & 27 & 522 & MO & TO & \num{4.62387} & $\leq 3$ \\
        14 & 15 & 526 & \num{114.509} & TO & \num{1.14742} & $>3$ & 29 & 572 & MO & TO & \num{6.11855} & $\leq 3$ \\
        15 & 16 & 574 & \num{339.202} & TO & \num{1.35874} & $>3$ & 31 & 621 & MO & TO & \num{191.303} & $\leq 3$ \\
        16 & 17 & 630 & MO & TO & \num{1.29845} & $>3$ & 33 & 682 & MO & TO & \num{23.1212} & $\leq 3$ \\
        17 & 18 & 700 & MO & TO & \num{1.39946} & $>3$ & 35 & 756 & MO & TO & \num{30.0703} & $\leq 3$ \\
        18 & 19 & 761 & MO & TO & \num{1.95295} & $>3$ & 37 & 820 & MO & TO & TO & N/A \\
        19 & 20 & 821 & MO & TO & \num{2.18479} & $>3$ & 39 & 883 & MO & TO & TO & N/A \\
        20 & 21 & 882 & MO & TO & \num{3.21167} & $>3$ & 41 & 949 & MO & TO & TO & N/A \\
        \midrule
        PAR2 &  &  & \num{525.555} & \num{1045.67} & \num{0.833219} &  &  &  & \num{1004.94} & \num{1315.87} & \num{313.348} &  \\
        \bottomrule
    \end{tabular}
    \caption{Results for the differential privacy experiment.
        ``$\Rop$'' and ``Cls.\@'' denote the number of weighted variables and clauses;
        the solver columns show the runtime in seconds,
        or ``TO''/``MO'' for timeouts/memory-outs;
        ``Ratio'' shows whether the maximum ratio between a pair of adjacent data sets among all possible outcomes exceeds $\lambda=3$
        (N/A if no solver finished).
        The last row gives the PAR2 score.}
    \label{table:exp_DP}
\end{table*}

For the differential privacy experiment,
we ask whether the two protocols from \cref{sec:application_DP} are differentially private with a given ratio $\lambda=3$ for up to $n=20$ participants,
which translates to whether the difference between $\PR{\MM_i(D)=o}$ and $\lambda\cdot\PR{\MM_i(D')=o}$ can be positive.
This can be encoded into SSAT formulas with signed weights.
We note that although the formula is in the form of maximum model counting,
some existential assignments induce a negative weight.
Therefore,
\tool{d4Max\textsuperscript{*}} cannot be used for such instances.

The results are summarized in \cref{table:exp_DP}.
The solving time of \tool{SharpSSAT} and \tool{ClauSSat} increases drastically with $n$,
and since $\MM_2$ involves more random coin flips,
it is also harder to solve than $\MM_1$.
\tool{ElimSSAT} scales much further:
it solves all instances of $\MM_1$ within \qty{4}{\second} and the instances of $\MM_2$ up to $n=17$.
Note that the matrices $\phi$ admit compact BDDs under a suitable variable order due to their cardinality-style structure,
and therefore \tool{ElimSSAT} can solve them efficiently as long as the ordering heuristics find such an order.

As discussed in \cref{sec:application_DP},
$\MM_1$ is not differentially private,
i.e.,
the ratio in probability can be arbitrarily large.
This is witnessed by the outcome $o=n-1$,
under the inputs $D=(0,1,\dots,1)$ and $D'=(1,\dots,1)$,
with probabilities $\PR{\MM_1(D)=o}=\frac{1}{2}$ and $\PR{\MM_1(D')=o}=0$.
The experimental results confirm this,
where the ratio is shown to be greater than $3$ in all cases for $\MM_1$.
On the other hand,
$\MM_2$ is differentially private,
and the experiment confirms this by showing that the ratio never exceeds $3$ in the solved cases.
While the experiment is simplified,
it showcases the possibility of utilizing SSAT with signed weights for differential privacy analysis.

This experiment serves as a step towards a practical tool for verifying differential privacy of (loopless) Boolean programs,
which is the motivation behind the work of \citet{DP_complexity_loopless}.
Previously,
\citet{decide_DP} implemented one such checker,
but their algorithm focuses on the handling of continuous Laplace noise,
while the combinatorial search is an explicit, tree-like path enumeration.
Our approach therefore complements their method by optimizing the combinatorial search using SSAT solving.

\section{Conclusion and Future Directions}\label{sec:conclusion}
In this paper,
we proposed a generalization of SSAT that allows randomized quantifiers to carry signed weights,
thereby enabling optimization under conflicting goals.
We discussed its properties and demonstrated how to solve it through a conversion to standard SSAT.
While preliminary experiments show the potential of this approach,
formulas with signed weights still pose a tough challenge for state-of-the-art SSAT solvers,
motivating further studies of dedicated solvers.

To mitigate the limitations of the current solvers,
we aim to develop dedicated preprocessing and solving procedures for SSAT with signed weights,
as well as to improve SSAT solving for formulas with XOR structure beyond the well-studied CNF-XOR format.
In addition,
we plan to investigate the formalism induced by the (contextless) recursive semantics and explore its connection to existing formalisms.
Moreover,
for tasks requiring iterative computations,
such as determining the optimal privacy ratio,
we plan to utilize strategy generation~\cite{sharpssat} and incremental solving~\cite{KC_SSAT} of SSAT solvers to speed up the computation.

\section*{AI Statement}
An AI assistant (Claude, Anthropic) was used to help with
experiment design, benchmark generation, solver execution, and data collection and analysis,
to draft parts of the experimental section,
and to proofread the remainder of the text.
All code, results, and text were reviewed and verified by the authors,
who take full responsibility for the content of this paper.

\section*{Acknowledgments}
This work was supported in part by the National Science and Technology Council (NSTC) of Taiwan under Grant 114-2221-E-002-183-MY3 and MediaTek Inc.
The first author was also supported by the NSTC Graduate Research Fellowship and the Synopsys -- Prof.\@ Chung Laung Liu Ph.D.\@ Scholarship Program.

\bibliography{ref}

\appendix

\section{Omitted Proofs}\label{app:proof}
For ease of reading,
we restate each proposition and theorem before their proof.

\subsection{Proof of \Cref{prop:conv_simple}}\label{app:proof_conv_simple}
\begin{proof}
    We have
    \[
        \begin{array}{RCL}
            \W{\Phi'|_{\FF}} & = & \W{\QQ|_{\FF},\R{-\frac{1}{2},-\frac{1}{2}} z.\,\phi|_{\FF}}                                   \\[2mm]
                             & = & \sum_{\alpha'\in \Ass{\vr\cup\Set{z}}:\phi|_{\FF}[\alpha']=\top}\prod_{l\in\alpha'}w(l)        \\
                             & = & \sum_{\alpha\in \Ass{\vr}:\phi|_{\FF}[\alpha]=\top}\!\bigg(\prod_{l\in\alpha\sqcup\Set{z}}w(l) \\
                             &   & {}+\prod_{l\in\alpha\sqcup\Set{\neg z}}w(l)\bigg)                                             \\[5mm]
                             & = & -\sum_{\alpha\in \Ass{\vr}:\phi|_{\FF}[\alpha]=\top}\prod_{l\in\alpha}w(l)                     \\
                             & = & -\PR{\Phi|_{\FF}}\,.
        \end{array}
    \]
    On the other hand,
    \[
        \begin{array}{RCL}
            \PR{\Phi''|_{\FF}} & = & \PR{\QQ|_{\FF}.\,\neg\phi|_{\FF}}                                                     \\[2mm]
                               & = & \sum_{\alpha\in \Ass{\vr}:\neg\phi|_{\FF}[\alpha]=\top}\prod_{l\in\alpha}w(l)         \\[5mm]
                               & = & \sum_{\alpha\in \Ass{\vr}}\prod_{l\in\alpha}w(l)-\sum_{\substack{\alpha\in \Ass{\vr}: \\\phi|_{\FF}[\alpha]=\top}}\prod_{l\in\alpha}w(l) \\[5mm]
                               & = & \PR{\QQ|_{\FF}.\,\top}-\PR{\Phi|_{\FF}}                                               \\
                               & = & 1+\W{\Phi'|_{\FF}}\,,
        \end{array}
    \]
    which concludes the proof.
\end{proof}

\subsection{Proof of \Cref{thm:conversion}}\label{app:proof_conversion}

\begin{proof}
    Recall,
    as noted in \cref{sec:two_def},
    that by subjecting an SSAT formula to a Skolem function $\FF$,
    the instance reduces to one of WMC,
    since all existential variables are replaced with a function over the randomized ones.
    Thus,
    by \cref{prop:WMC_determinism},
    \begin{align*}
        \W{\tilde{\QQ}|_{\FF}.\,\Paren*{\psi\oplus\phi}|_{\FF}}=\W{\tilde{\QQ}|_{\FF}.\,(\psi\wedge\neg\phi)|_{\FF}} \\
        +\W{\tilde{\QQ}|_{\FF}.\,(\neg\psi\wedge\phi)|_{\FF}}\,,
    \end{align*}
    and
    \[
        \W{\Phi|_{\FF}}=\W{\QQ|_{\FF}.\,(\psi\wedge\phi)|_{\FF}}+\W{\QQ|_{\FF}.\,(\neg\psi\wedge\phi)|_{\FF}}\,.
    \]
    Since $(\neg\psi\wedge\phi)|_{\FF}=\neg\psi\wedge(\phi)|_{\FF}$ implies $\neg\psi$,
    by \cref{prop:neg_branch},
    we know that every assignment $\alpha$ that satisfies $(\neg\psi\wedge\phi)|_{\FF}$ must satisfies $\prod_{l\in\alpha} w(l)>0$ with respect to the prefix $\QQ$.
    Therefore,
    \[
        \W{\QQ|_{\FF}.\,(\neg\psi\wedge\phi)|_{\FF}}=\W{\tilde{\QQ}|_{\FF}.\,(\psi\wedge\phi)|_{\FF}}\,.
    \]
    Similarly,
    since $(\psi\wedge\phi)|_{\FF}=\psi\wedge(\phi)|_{\FF}$ implies $\psi$,
    by \cref{prop:neg_branch},
    we have
    \[
        \W{\QQ|_{\FF}.\,(\psi\wedge\phi)|_{\FF}}=\W{\Paren*{\tilde{\QQ},\R{-\frac{1}{2},-\frac{1}{2}}z}|_{\FF}.\,(\psi\wedge\phi)|_{\FF}}\,,
    \]
    which can be rewritten as
    \[
        \W{\tilde{\QQ}|_{\FF}.\,\neg(\psi\wedge\phi)|_{\FF}}-\W{\tilde{\QQ}|_{\FF}.\,\top}
    \]
    using the same reasoning as that in \cref{prop:conv_simple}.
    Piecing everything together and further decomposing $\top$ and $\neg(\psi\wedge\phi)$ using \cref{prop:WMC_determinism},
    we get
    \[
        \begin{array}{RL}
              & \W{\tilde{\QQ}|_{\FF}.\,\Paren*{\psi\oplus\phi}|_{\FF}}-\W{\Phi|_{\FF}}                                                       \\[2mm]
            = & \W{\tilde{\QQ}|_{\FF}.\,(\psi\wedge\neg\phi)|_{\FF}}+\cancel{\W{\tilde{\QQ}|_{\FF}.\,(\neg\psi\wedge\phi)|_{\FF}}}            \\[2mm]
              & {}-\W{\QQ|_{\FF}.\,(\psi\wedge\phi)|_{\FF}}-\cancel{\W{\QQ|_{\FF}.\,(\neg\psi\wedge\phi)|_{\FF}}}                             \\[2mm]
            = & \W{\tilde{\QQ}|_{\FF}.\,(\psi\wedge\neg\phi)|_{\FF}}                                                                          \\
              & {}-\Paren*{\W{\tilde{\QQ}|_{\FF}.\,\neg(\psi\wedge\phi)|_{\FF}}-\W{\tilde{\QQ}|_{\FF}.\,\top}}                                \\[2mm]
            = & \cancel{\W{\tilde{\QQ}|_{\FF}.\,(\psi\wedge\neg\phi)|_{\FF}}} -\W{\tilde{\QQ}|_{\FF}.\,\neg\psi|_{\FF}}                       \\[2mm]
              & {}-\cancel{\W{\tilde{\QQ}|_{\FF}.\,(\psi\wedge\neg\phi)|_{\FF}}}+\W{\tilde{\QQ}|_{\FF}.\,\top}                                \\[2mm]
            = & -\cancel{\W{\tilde{\QQ}|_{\FF}.\,\neg\psi}}+\Paren*{\W{\tilde{\QQ}|_{\FF}.\,\psi}+\cancel{\W{\tilde{\QQ}|_{\FF}.\,\neg\psi}}} \\[2mm]
            = & \W{\tilde{\QQ}|_{\FF}.\,\psi}\,.
        \end{array}
    \]
\end{proof}

\subsection{Proof of \Cref{prop:xor_counting}}\label{app:proof_xor_counting}

\begin{proof}
    We write $u_i^{\top}\coloneqq w(l_i)$,
    $u_i^{\bot}\coloneqq w(\neg l_i)$,
    $P_j\coloneqq\prod_{i=1}^{j}(u_i^{\top}+u_i^{\bot})$,
    and $\psi'\coloneqq\bigoplus_{i=1}^{k-1} l_i$ to ease notation.
    Note that
    \[
        \begin{array}{RCL}
            \W{\psi} & = & u_{k}^{\top} \W{\neg\psi'}+u_{k}^{\bot} \W{\psi'}                 \\[2mm]
                     & = & u_{k}^{\top} \Paren*{P_{k-1}-\W{\psi'}}+u_{k}^{\bot} \W{\psi'}      \\
                     & = & u_{k}^{\top}P_{k-1}+ \Paren*{u_{k}^{\bot}-u_{k}^{\top}} \W{\psi'}\,,
        \end{array}
    \]
    which can be computed in constant time given $\W{\psi'}$ and $P_{k-1}$.
    By precomputing and reusing $P_j$ from $j=1$ to $k-1$,
    the whole thing can be computed in linear time iteratively.
\end{proof}

\section{Additional Examples}\label{app:ex}

We provide additional examples to illustrate important concepts introduced in the paper.

\Cref{ex:two_def} demonstrate that the recursive and strategy-based semantics coincide for standard SSAT formulas,
as discussed in \cref{sec:two_def}.

\begin{example}\label{ex:two_def}
    Consider the SSAT formula
    \[
        \Phi_1=\R{\frac{1}{2}} x,\exists y.\,(x\leftrightarrow y)\,.
    \]
    The first definition gives
    \[
        \begin{array}{RCL}
            \PR{\Phi_1} & = & \PR{\R{\frac{1}{2}} x,\exists y.\,(x\leftrightarrow y)}                                                 \\[2mm]
                        & = & \frac{1}{2}\PR{\exists y.\,(\bot\leftrightarrow y)}+\frac{1}{2}\PR{\exists y.\,(\top\leftrightarrow y)} \\[2mm]
                        & = & \frac{1}{2}\max\Paren*{\PR{\bot\leftrightarrow \bot},\PR{\bot\leftrightarrow \top}}                     \\
                        &   & {}+\frac{1}{2}\max\Paren*{\PR{\top\leftrightarrow \bot},\PR{\top\leftrightarrow \top}}                  \\[2mm]
                        & = & \frac{1}{2}\max\Paren*{1,0}+\frac{1}{2}\max\Paren*{0,1}                                                 \\[2mm]
                        & = & 1\,.
        \end{array}
    \]
    Using the strategy $\FF=(f_{y})=(x)$,
    the second definition also gives
    \[
        \PR{\Phi_1}=\W{\Phi_1|_{\FF}}=\W{\R{\frac{1}{2}} x.\,(x\leftrightarrow x)}=1\,.
    \]
\end{example}

\Cref{ex:two_def_neg} shows that the same does not hold when signed weights are introduced.
It particular,
it shows that maximizing locally,
as done in the recursive semantics,
may contribute negatively to the overall weight,
which is the concern of the strategy-based semantics,
with the introduction of signed weights.

\begin{example}\label{ex:two_def_neg}
    Consider the SSAT formula with signed weights
    \[
        \Phi_2=\R{-\frac{1}{2},-\frac{1}{2}} z,\R{\frac{1}{2},\frac{1}{2}} x,\exists y.\,(x\leftrightarrow y)\,,
    \]
    which is a modification of $\Phi_1$ in \cref{ex:two_def}.
    The recursive semantics give
    \[
        \begin{array}{RCL}
            \W[1]{\Phi_2} & = & \W[1]{\R{-\frac{1}{2},-\frac{1}{2}} z,\R{\frac{1}{2},\frac{1}{2}} x,\exists y.\,(x\leftrightarrow y)}        \\[2mm]
                          & = & -\W[1]{\R{\frac{1}{2},\frac{1}{2}} x,\exists y.\,(x\leftrightarrow y)}                                       \\[2mm]
                          & = & -\frac{1}{2}\W[1]{\exists y.\,(\top\leftrightarrow y)}\\[2mm]
                          &   & {}-\frac{1}{2}\W[1]{\exists y.\,(\bot\leftrightarrow y)} \\[2mm]
                          & = & -\frac{1}{2}\max\Paren*{\W[1]{(\top\leftrightarrow \top)},\W[1]{(\top\leftrightarrow \bot)}}                 \\[2mm]
                          &   & {}-\frac{1}{2}\max\Paren*{\W[1]{\bot\leftrightarrow \top},\W[1]{\bot\leftrightarrow \bot}}                   \\[2mm]
                          & = & -\frac{1}{2}\max\Paren*{1,0}-\frac{1}{2}\max\Paren*{0,1}                                                     \\[2mm]
                          & = & -\frac{1}{2}-\frac{1}{2}                                                                                     \\[2mm]
                          & = & -1\,.
        \end{array}
    \]
    On the other hand,
    using the strategy $\FF=(\neg x)$,
    the second definition gives
    \[
        \begin{array}{RCL}
            \W[2]{\Phi_2} & \geq & \W{\Phi_2|_{\FF}}                                                                             \\
                          & =    & \W{\R{-\frac{1}{2},-\frac{1}{2}} z,\R{\frac{1}{2},\frac{1}{2}} x.\,(x\leftrightarrow \neg x)} \\
                          & =    & 0>-1                                                                                          \\
                          & =    & \W[1]{\Phi_2}\,.
        \end{array}
    \]

    Note that even though $z$ does not appear in the matrix of the formula,
    its negative weights affect the final weight of both semantics.
\end{example}

\begin{figure*}[t]
    \centering
    \begin{subfigure}{0.33\textwidth}
        \centering
        \includegraphics[width=0.8\textwidth]{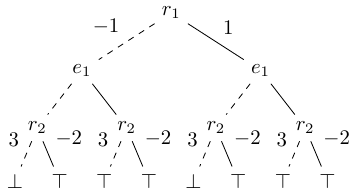}%
        \caption{Original tree for $\Phi$.}
    \end{subfigure}%
    \begin{subfigure}{0.34\textwidth}
        \centering
        \includegraphics[width=0.8\textwidth]{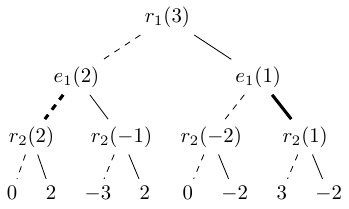}%
        \caption{Tree with weights propagated to the leaves.}
    \end{subfigure}%
    \begin{subfigure}{0.33\textwidth}
        \centering
        \includegraphics[width=0.8\textwidth]{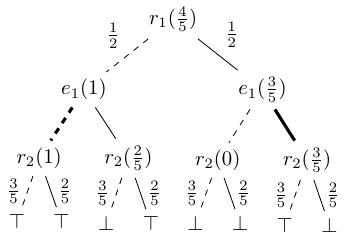}%
        \caption{Expansion tree for $\bar\Phi$.}
        \label{fig:example_tree_converted}
    \end{subfigure}%
    \caption{Expansion trees for \cref{ex:conversion}.
        The solid and dashed edges denote assigning the variable to $\top$ and $\bot$,
        respectively, and the thickened edges denote the optimal strategy.}
    \label{fig:example_tree}
\end{figure*}

Finally,
we verify the conversion of \cref{ex:conversion} on its expansion trees.
\Cref{fig:example_tree} shows the expansion of $\Phi$.
By propagating the weights to the leaves,
we can see that the optimal strategy is $\FF=(r_1)$,
achieving the weight $\W{\Phi}=\W{\Phi|_{\FF}}=3$.

On the other hand,
we have
\(
\W{\R{1,1} r_1,\allowbreak\R{2,3} r_2.\,\allowbreak\neg r_1\oplus r_2}\allowbreak=1\cdot 3\allowbreak+1\cdot 2=5
\).
Finally,
\cref{fig:example_tree_converted} shows that the optimal strategy $\FF=(f_{e_1})=(r_1)$ gives a satisfying probability $\PR{\bar\Phi}=\PR{\bar\Phi|_{\FF}}=\frac{4}{5}$.
Altogether we get
\(
\W{\Phi}=10\cdot \frac{4}{5}-5=3
\).

\section{Context-Aware Recursive Definition of SSAT with Signed Weights}\label{app:context}
To define it formally,
we write $\ctx\in\Set{\max,\min}$ as superscript in the definition of $\WW_2$ to denote the current context,
$\sgn(x)$ to denote the sign of any real number $x$,
i.e.,
\[
    \sgn(x)=\begin{dcases*}
        1  & if $x\geq 0$ \\
        -1 & otherwise.
    \end{dcases*}
\]
In addition,
we define
\[
    1\circ\max=-1\circ\min=\max\,,
\]
and similarly
\[
    1\circ\min=-1\circ\max=\min
\]
to ease notation.

We now give the formal recursive semantics for $\WW_2^{\ctx}$:
\begin{itemize}[itemsep=6pt]
    \item $\ctxW{\ctx}{\top}=1$, $\ctxW{\ctx}{\bot}=0$,
    \item $\ctxW{\ctx}{\exists v.\, \Phi'}=\ctx(\ctxW{\ctx}{\Phi'[\bot/v]},\ctxW{\ctx}{\Phi'[\top/v]})$, and
    \item $\ctxW{\ctx}{\R{w^{\top},w^{\bot}} v.\, \Phi'}= w^{\top}\cdot\ctxW{\sgn(w^{\top})\circ\ctx}{\Phi'[\top/v]}+w^{\bot}\cdot\ctxW{\sgn(w^{\bot})\circ\ctx}{\Phi'[\bot/v]}$.
\end{itemize}

The newly defined recursive semantics with context coincide with the strategy-based semantics,
as formally stated in \cref{prop:eq_rec}.
The intuition is similar to how the recursive and strategy-based definition coincide for standard SSAT---the linear quantification structure makes local optimization also globally optimal,
The difference is that,
when signed weights are introduced,
whether to maximize or minimize locally depends on the context.

\begin{proposition}\label{prop:eq_rec}
    Let $\Phi$ be an SSAT formula with signed weights.
    Then,
    $\W[2]{\Phi}=\ctxW{\max}{\Phi}$.
\end{proposition}
\begin{proof}
    We prove this by induction on the number $n$ of variables.
    For the sake of the proof,
    we also need a minimizing version of $\WW_2$:
    \[
        \W[3]{\Phi}\coloneqq \min_{\FF}\W{\phi|_{\FF}}\,.
    \]
    We show,
    in addition to the proposition,
    that $\W[3]{\Phi}=\ctxW{\min}{\Phi}$.

    When $n=0$,
    both statements hold,
    since $\W[2]{\top}=\W[3]{\top}=1=\ctxW{\ctx}{\top}$ and $\W[2]{\bot}=\W[3]{\bot}=0=\ctxW{\ctx}{\bot}$,
    for $\ctx\in\Set{\max,\min}$.

    Suppose both statements hold when $n=k$.
    When $n=k+1$,
    let $\Phi=Q_v v.\,\Phi'$.
    We write $\Phi^{\top}$ for $\Phi[\top/v]$ and $\Phi^{\bot}$ for $\Phi[\bot/v]$ for simplicity,
    and distinguish two cases:

    \begin{case}
        Suppose $Q_v=\exists$.
        Let $\FF_1$ be a strategy for $\Phi$ such that $\W[2]{\Phi}=\W{\Phi|_{\FF}}$,
        and let $f_v\in \FF$ be the Skolem function for $v$.
        Since $v$ is the leftmost variable,
        $f_v$ must be a constant function.
        W.l.o.g.,
        assume that $f_v=\top$.
        Let $\FF_1'$ be the strategy for $\Phi^{\top}$ obtained from removing $f_v$ from $\FF_1$.
        Let $\FF_2'$ be the strategy for $\Phi^{\bot}$ such that $\W[2]{\Phi^{\bot}}=\W{\Phi^{\bot}|_{\FF_2'}}$.
        Let $\FF_2$ be the strategy for $\Phi$ obtained from adding $f_v=\top$ to $\FF_2'$.
        Note that $\FF_1$ is an optimal strategy for $\Phi$,
        $\FF_1'$ is an optimal strategy for $\Phi^{\top}$,
        and $\FF_2'$ is an optimal strategy for $\Phi^{\bot}$.

        We have
        \begin{itemize}
            \item $\W{\Phi|_{\FF_1}}\geq\W{\Phi|_{\FF_2}}$ by the optimality of $\FF_1$,
            \item $\W{\Phi|_{\FF_1}}=\W{\Phi^{\top}|_{\FF_1'}}=\W[2]{\Phi^{\top}}=\ctxW{\max}{\Phi^{\top}}$ by the induction hypothesis and the optimality of $\FF_1'$, and
            \item $\W{\Phi|_{\FF_2}}=\W{\Phi^{\bot}|_{\FF_2'}}=\W[2]{\Phi^{\bot}}=\ctxW{\max}{\Phi^{\bot}}$ by the induction hypothesis and the optimality of $\FF_2'$.
        \end{itemize}
        Therefore,
        \[
            \begin{array}{RCL}
                \ctxW{\max}{\Phi} & = & \max(\ctxW{\max}{\Phi^{\top}},\ctxW{\max}{\Phi^{\bot}}) \\[2mm]
                                  & = & \max(\W{\Phi|_{\FF_1}},\W{\Phi|_{\FF_2}})               \\[2mm]
                                  & = & \W{\Phi|_{\FF_1}}\,.
            \end{array}
        \]
    \end{case}
    \begin{case}
        Suppose $Q_v=\R{w^{\top},w^{\bot}}$.
        W.l.o.g.,
        assume that $w^{\top}\geq 0$ and $w^{\bot}<0$.

        Let $\FF$ be a strategy for $\Phi$ such that $\W[2]{\Phi}=\W{\Phi|_{\FF}}$.
        Let $\FF^{\top}$ (resp., $\FF^{\bot}$) be the strategy obtained from replacing each occurrence of $v$ in $\FF$ with $\top$ (resp., $\bot$).
        Since $v$ is the leftmost variable,
        every existential variable can depend on $v$.
        Thus,
        we have $\W[2]{\Phi^{\top}}=\W{\Phi|_{\FF^{\top}}}$ and $\W[3]{\Phi^{\bot}}=\W{\Phi|_{\FF^{\bot}}}$.
        It follows that
        \[
            \begin{array}{RCL}
                \ctxW{\max}{\Phi} & = & w^{\top}\cdot\ctxW{\max}{\Phi^{\top}}+w^{\bot}\cdot\ctxW{\min}{\Phi^{\bot}} \\[2mm]
                                  & = & w^{\top}\cdot\W[2]{\Phi^{\top}}+w^{\bot}\cdot\W[3]{\Phi^{\bot}}             \\[2mm]
                                  & = & \W[2]{\Phi}\,.
            \end{array}
        \]
    \end{case}
    The proof that $\W[3]{\Phi}=\ctxW{\min}{\Phi}$ follows analogously.
\end{proof}

\section{SSAT Encoding of the Applications}\label{app:encoding}
We discuss how the applications can be formulated using SSAT with signed weights here.
To ease notation,
we allow variables to take on values from a finite set of integer values using the bit-vector theory.
In this case,
we interpret Boolean values $\top$ and $\bot$ as $1$ and $0$,
respectively,
and allow arithmetic operations and comparisons on them.
Such formulas can then be translated back into Boolean formulas through bit-blasting.

\subsection{Randomly Mapped Cache}\label{app:encoding_CaSA}
We follow the terminology of \citet{CaSA} and consider the following task:
Given a subchannel mapping graph with receiver set $R$,
transmitter set $T$,
carrier set $C$,
and subchannels $S$,
find a number $a\geq 1$ that maximizes the difference in the probability that at least $a$ receiver addresses observe a modulation when the secret bit is $1$ and $0$.

For simplicity,
we assume there are $k$ hash groups,
and that the preconditioning results in a uniform distribution across all valid carrier set mappings.

We define the following variables:
\begin{itemize}
    \item For each address in $R$ (resp., $T$, $C$),
          a variable $r$ (resp., $t$, $c$) with $k$ possible values denotes to which hash group the corresponding address is assigned.
    \item For each address in $R$, a Boolean variable $o_r$ denotes whether $r\in R$ observes a modulation.
    \item A Boolean variable $b$ denotes the secret bit.
    \item An integer variable $a$ with value ranging from $0$ to $\Abs{R}$ denotes the number $a$.
\end{itemize}
To ease notation,
we write $h(\ell)\in S$ to denote the subchannel that the literal $\ell$ is assigned to for any literal of $R\cup T\cup C$.

The SSAT formula is as follows:
\[
    \exists\bar{a},\R{1,-1}b,\R{\frac{1}{2}}T,\R{\frac{1}{2}} C,\R{\frac{1}{2}} R,\R{1,1} O.\,\phi\,,
\]
where $\phi$ consists of the following constraints:
\begin{itemize}
    \item For each subchannel $s$: $\sum_{\ell_r:h(\ell_r)=s}(\ell_r)\leq 1$.
    \item For each receiver address $r$:
          \begin{align*}
               & \ite\bigg(b,o_r\leftrightarrow \ite\Paren[\bigg]{r,\bigvee_{\substack{\ell:h(\ell)=h(r),                                            \\\var(\ell)\in T\cup C}}\ell,\bigvee_{\substack{\ell:h(\ell)=h(\neg r)\\,\var(\ell)\in T\cup C}}\ell},\\
               & o_r\leftrightarrow \ite\Paren[\bigg]{r, \bigvee_{\ell_c:h(\ell_c)=h(r)}\ell_c, \bigvee_{\ell_c:h(\ell_c)=h(\neg r)}\ell_c}\bigg)\,.
          \end{align*}
    \item $\sum_{r\in R} o_r \geq \bar{a}$.
\end{itemize}

The first constraint states that at most one receiver address is mapped to each subchannel.
The second constraint encodes the difference in probability of observing a modulation at receiver address $r$ in the case where the secret bit $b$ is $1$ versus when it's $0$:
If it's $1$,
then a modulation is observed by $r$ if and only if either a transmitter or a carrier (or both) address is assigned to the same subchannel;
if it's $0$,
then a modulation is observed if and only if a carrier address is assigned to the same subchannel.
Finally,
the last constraint asks whether the number of observed modulations exceeds the threshold $\bar{a}$.
\subsection{Differential Privacy}\label{app:encoding_DP}
We consider here the two protocols given in \cref{sec:application_DP}.
Suppose $n$ people are surveyed,
and by symmetry,
we may assume the two data sets $D$ and $D'$ differ only in the data for the first person.

Let $x=\PR{\MM(D)=o}$ and $y=\PR{\MM(D')=o}$.
The goal is to determine whether $x/y>\lambda$ for some combination of $o$, $D$, and $D'$.
This is equivalent to asking whether $x>\lambda y$,
which can be encoded into SSAT with signed weights by asking whether $\max_{o,D,D'}x-\lambda y>0$.
The difference $x -\lambda y$ can be encoded using a weighted variable with weights $(1,-\lambda)$ as shown below.

For $\MM_1$,
we define the following variables:
\begin{itemize}
    \item For $i=1,\dots,n$,
          a Boolean variable $d_i$ denotes whether they support the policy or not.
    \item For $i=1,\dots,n$,
          a Boolean variable $c_i$ denotes the outcome of their coin flip.
    \item A Boolean variable $s$ to compute the difference.
    \item An integer variable $\bar{o}$ with value ranging from $0$ to $n$ denotes the outcome of the survey.
\end{itemize}

The SSAT formula is as follows:
\[
    \exists d_1,\dots,d_n,\exists\bar{o},\R{1,-\lambda}s,\R{\frac{1}{2}}c_1,\dots,c_n.\,\phi\,,
\]
where
\[
\begin{array}{RCL}
    \phi&\coloneqq& \ite\bigg(s,\bar{o}=\sum_{i=1}^n (d_i\vee c_i),\\
&&    \bar{o}=(\neg d_1\vee c_1)+\sum_{i=2}^n (d_i\vee c_i)\bigg)\,.
\end{array}
\]

The ``then'' part of the ite operator encodes the case for the original set $D$,
while the ``else'' part encodes the case for $D'$,
where $d_1$ is flipped.
In both parts,
we count the probability that $\bar{o}$ equals the number of people that answered ``yes,''
which is the number of people who either supports the policy or flipped heads.

For $\MM_2$,
we define the following variables:
\begin{itemize}
    \item For $i=1,\dots,n$,
          a Boolean variable $d_i$ denotes whether they support the policy or not.
    \item For $i=1,\dots,n$,
          two Boolean variables, $c_{i,1}$ and $c_{i,2}$, denote the outcome of their coin flips.
    \item A Boolean variable $s$ to compute the difference.
    \item An integer variable $\bar{o}$ with value ranging from $0$ to $n$ denotes the outcome of the survey.
\end{itemize}

The SSAT formula is as follows:
\[
\begin{array}{L}
    \exists d_1,\dots,d_n,\exists\bar{o},\R{1,-\lambda}s,\\
    \R{\frac{1}{2}}c_{1,1},\dots,c_{n,1},c_{1,2},\dots,c_{n,2}.\,\phi\,,
\end{array}
\]
where
\begin{align*}
     & \phi\coloneqq \ite\bigg(s,\bar{o}=\sum_{i=1}^n \maj(d_i,c_{i,1},c_{i,2}),              \\
     &\quad \bar{o}=\maj(\neg d_1,c_{1,1},c_{1,2})+\sum_{i=2}^n \maj(d_i,c_{i,1},c_{i,2})\bigg)\,.
\end{align*}

Similar to the formulation for $\MM_1$,
the ``then'' part of the ite operator encodes the case for the original set $D$,
while the ``else'' part encodes the case for $D'$.
However,
a person now answers ``yes'' if either at least two heads are flipped or that they support the policy and at least one head is flipped,
i.e.,
the majority of their truthful answer plus the two coin flips are yes.

\section{Construction of the Circuit Benchmarks}\label{app:exp_impact}

Each circuit is converted into an and-inverter graph using \tool{abc}~\cite{abc}.
Candidate matrices (\cref{sec:exp_impact}) are built from randomly chosen outputs,
and candidates with cones of influence containing fewer than 16 primary inputs are discarded.
They are then encoded into CNF using Tseitin transformation.
The primary inputs are shuffled and split evenly among the quantifier blocks,
and the negatively weighted variables are chosen uniformly among the randomized variables.
\Cref{table:exp_impact_bench} summarizes the 53 reference formulas.
For reference formulas whose cone has at most 32 primary inputs,
the exact value of every formula was computed by exhaustive evaluation and agreed with all solver results.

\begin{table}[t]
    \centering
    \begin{tabular}{lrrrr}
        \toprule
        Prefix & \#Ref. & PIs & $\Abs{\vr}$ & ANDs \\
        \midrule
        RE   & 10 & 58.9 & 29.7 & 476.6 \\
        RER  & 26 & 46.2 & 30.7 & 254.6 \\
        RERE & 17 & 44.1 & 22.4 & 340.3 \\
        \bottomrule
    \end{tabular}
    \caption{Benchmark statistics for the experiment on the impact of signed weights for each prefix type.
        ``\#Ref.'' denotes the number of reference formulas used;
        ``PIs'' denotes the average number of primary inputs in the input cone of the matrix;
        ``$\Abs{\vr}$'' the average number of randomized variables;
        and ``ANDs'' the average number of AND gates.
        The reference formulas range from 16 to 119 PIs and from 21 to 2251 AND gates.}
    \label{table:exp_impact_bench}
\end{table}

\end{document}